\documentclass[10pt,twocolumn]{article}
\usepackage[letterpaper,margin=0.75in,columnsep=0.26in]{geometry}
\usepackage{newtxtext,newtxmath}
\usepackage{microtype,graphicx,booktabs,tabularx,multirow,enumitem,balance}
\usepackage[round,authoryear]{natbib}
\usepackage{xcolor,hyperref,caption,subcaption,algorithm,algpseudocode}
\definecolor{linkblue}{HTML}{285D75}
\hypersetup{colorlinks=true,linkcolor=linkblue,citecolor=linkblue,urlcolor=linkblue,
 pdftitle={Specialize by Subtraction: Deployment-Specific Configuration of Coding Agents},pdfauthor={Shu Chi and Xiangyu Wen}}
\setlist{nosep,leftmargin=*}

\newcommand{\tool}[1]{\textit{#1}}

\newcommand{\R}{\widehat{R}}

\title{\LARGE\bfseries Specialize by Subtraction:\\Deployment-Specific Configuration of Coding Agents}
\author{Shu Chi\qquad Xiangyu Wen\\[2pt]
\normalsize The Chinese University of Hong Kong\\[1pt]
\small\texttt{1155281425@link.cuhk.edu.hk}\qquad\texttt{xywen22@cse.cuhk.edu.hk}}
\date{}
\begin{document}
\twocolumn[\begin{@twocolumnfalse}
\maketitle
\vspace{-2.0em}
\begin{abstract}
Coding agents receive tool definitions and instructions for capabilities that a deployment may rarely use. We present \textbf{specialization by subtraction}, a deployment-level method for selecting a smaller tool set based on workload requirements, tool-use evidence, and dependencies. We preserve the definitions of retained tools and measure the effects on cost and completion over full task runs. On 50 Terminal-Bench tasks, specialization reduces recorded Claude Code charges by 24.2\%, with a 78.0\% completion rate for each configuration. On 24 held-out SWE-bench Verified tasks, it reduces Codex charges by 23.2\%, with a 56.3\% completion rate compared with 54.2\% for the original configuration. On 20 new SWE-bench Pro tasks, a Claude Code configuration generated from terminal-task records and fixed after development validation records 15.0\% lower charges and completes 95.0\% of runs compared with 97.5\% for the original. The 95\% cost interval includes both an increase and a reduction. These results show how deployment-specific tool selection can reduce costs and why the selected configuration should be evaluated on the intended workload.
\end{abstract}
\vspace{0.7em}
\end{@twocolumnfalse}]

\section{Introduction}
\label{sec:intro}
Coding agents are deployed for tasks such as repository repair and automated maintenance. These deployments differ in the work they assign, the resources they make available, and the deliverables they expect. They can nevertheless use the same harness, the software that supplies the model with its system prompt, tool definitions, and instructions for planning, editing, and managing context. A general-purpose harness may expose tools for web access, scheduling, or delegating work even when the deployment primarily needs to inspect files, edit code, and run tests in a local workspace.

The cost of this broad interface recurs during execution. When the harness includes tool definitions in successive requests, each request can carry definitions for capabilities that the agent never invokes. In our Claude Code experiments, a typical first request contains approximately 23,000 prompt tokens. One automatically selected configuration removes 17,196 prompt tokens, including tool definitions and related instructions. The corresponding effect on charges depends in part on whether those tokens would have been processed as uncached input, read from cache, or written to cache. A deployment can therefore reduce the amount of input it sends while seeing different monetary savings across runs.

Tool selection requires evidence about what the deployment needs. A tool-use record reveals capabilities that the agent actually uses, including operations that the deployment requirements may leave implicit. For example, the agent may need to stop a background command it launched during a task. A record covers only the runs that produced it. A capability required by the deployment may never appear in a small sample, and a retained tool may depend on another capability that was called infrequently. Selecting a tool set from call frequencies alone can miss both cases. Choosing the configuration at the deployment level allows the same decision to be reused across tasks with different individual tool calls.

The effects of tool removal also extend beyond the input cost of a request. With fewer tools, the agent may need additional calls to complete the same operation, or it may produce longer outputs or fail a task it previously completed. Prior work documents redundancy in harnesses and shows that reductions in token use can have different effects on monetary cost \citep{sharp,token_cost,gateway,harness}. This raises two questions. Which capabilities can a deployment remove while preserving the operations its tasks require? Does the resulting configuration reduce charges over complete task runs while maintaining completion?

We address these questions through \emph{specialization by subtraction} (Figure~\ref{fig:method}). Both manual and automatic selection use deployment requirements, dependencies, and available tool-use evidence. The number of retained tools follows from the selection for that deployment. The automatic procedure keeps every allowed group when records are incomplete. An adapter applies the selection to each harness, removing the eligible tool definitions and associated instructions while preserving the original working guidance and definitions of retained tools.

The adapter keeps the exposed tools and the prompt in agreement. For example, removing the tools for delegating work leaves the agent with fewer available operations. If the prompt still lists the available subagents or explains how to delegate to them, it continues to carry text for an operation the deployment has removed. We therefore associate each tool group with the prompt text that describes its use. We can then apply the same selection procedure across harnesses while accounting for differences in how each harness exposes tools and assembles instructions.

For development validation, we compare the candidate with the original configuration on the same tasks. We measure recorded charges and official task completion over full runs, including unsuccessful attempts. To adopt a candidate, we require lower aggregate charges and no repeated failures on tasks the original configuration completes. After adoption, we fix the configuration and evaluate it on new tasks to see how well the selection carries over beyond development.

{\clubpenalty=10000 Our evaluation covers terminal and repository tasks in Claude Code and Codex. Across 50 Terminal-Bench tasks, specialization reduces recorded Claude Code charges by 24.2\%, with a 78.0\% completion rate under each configuration. On held-out SWE-bench Verified tasks, it reduces Codex charges by 23.2\%, with a 56.3\% completion rate compared with 54.2\% for the original configuration. A configuration selected from terminal-task records also records 15.0\% lower charges on new SWE-bench Pro tasks and completes 95.0\% of runs, compared with 97.5\% for the original configuration. The confidence interval for the Pro cost estimate spans a cost increase and a reduction.\par}

We compare specialization with native tool search and SHarP-selected pruning. The component experiments remove file writing or replace working guidance, and the output-style controls help separate specialization from changes in how much the agent reports. Together, these comparisons test how different ways of reducing the interface affect full-run costs and task completion.

Our contributions are:
\begin{enumerate}[label=(\arabic*)]
\item A deployment-level procedure for selecting capabilities from requirements, tool-use records, and dependencies, with adapters that apply the selection to existing harnesses.
\item Paired evaluations of cost and completion on terminal and repository tasks, including an evaluation of a configuration fixed before testing on new tasks.
\item Comparisons with native tool search and SHarP-selected pruning, and ablations of tools and guidance that measure effects on request costs and task completion.
\end{enumerate}

\section{Motivation and Related Work}
\label{sec:motivation}
\subsection{The Cost of Unused Tools and Instructions}
\label{sec:overhead}
Tool definitions and instructions count toward input charges even if the model never calls those tools. The Claude Code version we study provides twenty tools (Table~\ref{tab:tool_groups}). The automatically generated configuration keeps five and removes 17,196 prompt tokens from tool definitions and related instructions.

Observed tool use is concentrated in a small subset of the available tools. Across 320 runs with all twenty tools available, only seven tools appear in the tool-call records. This suggests that a smaller tool set may be sufficient for the tasks we study.

\subsection{Why Measure Full Task Runs?}
\label{sec:validation_motivation}
Removing tool definitions and their associated instructions can lower input costs. The savings depend on how the removed tokens are billed and how the agent behaves with the reduced interface. Removing tools and instructions can change the number of model calls and the amount of reasoning and visible output. We therefore measure charges and official task completion over full task executions. Appendix~\ref{app:cost} gives a supporting example that holds the original request sequence fixed.

\subsection{Related Work}
\label{sec:related}

SHarP~\citep{sharp} measures the effect of removing one module at a time on development tasks and uses the results to rank modules for removal. The gateway studied by \citet{gateway} selects tools based on relevance, provides a way to retrieve omitted tools, and keeps the initial selection fixed for the conversation. \citet{tool_availability} show that unnecessary tool availability can alter answers even when tools are rarely called. Native tool search defers some tool definitions while preserving on-demand access. These approaches motivate comparing both the tool selection strategy and the capabilities that remain accessible. Our evaluation includes a Claude Code adaptation of SHarP's strategy and a comparison with native ToolSearch.

AgentDiet~\citep{agentdiet} reduces accumulated execution history by asking a language model to examine nearby steps and decide which earlier information to discard. \citet{token_cost} evaluate tool-output compression and context-reduction methods through paired coding-task runs, tracking provider-billed charges, cache usage, task success, and the sequence of actions taken by the agent. \citet{cache} compare caching the full context, only the system prompt, or context excluding dynamic tool results across providers on multi-turn research tasks. These studies address the cost of carrying and reusing context during execution.

A complementary line of work evaluates the harness and tools supplied to the agent. \citet{harness} run the same models and tasks through Claude Code, mini-SWE-agent, and OpenCode, and repeat identical configurations to distinguish differences between harnesses from variation between runs. \citet{restricted} compare default tool sets, a configuration retaining shell and file-reading/search tools, and a configuration exposing only \texttt{execute\_code}. They test each configuration on computation and repository-modification tasks in Claude Code and Codex CLI to examine how tool restrictions interact with task type and agent implementation.

Our approach reduces the tool definitions and associated instructions supplied to the model. We retain the capabilities that the deployment requires and account for their dependencies. Automatic selection also protects the tool groups observed in development runs.

Applying our configuration requires neither modifying execution history nor making additional LLM calls for compression. However, reducing the supplied tools and instructions can change the agent's subsequent behavior, so lower input overhead does not by itself guarantee a lower total cost. In the transfer experiments, we fix the configuration before evaluating it on new tasks. We measure monetary cost and task completion over full runs, including the effects of caching and changes in execution behavior.

\begin{figure*}[t]
\centering\includegraphics[width=0.9 \textwidth]{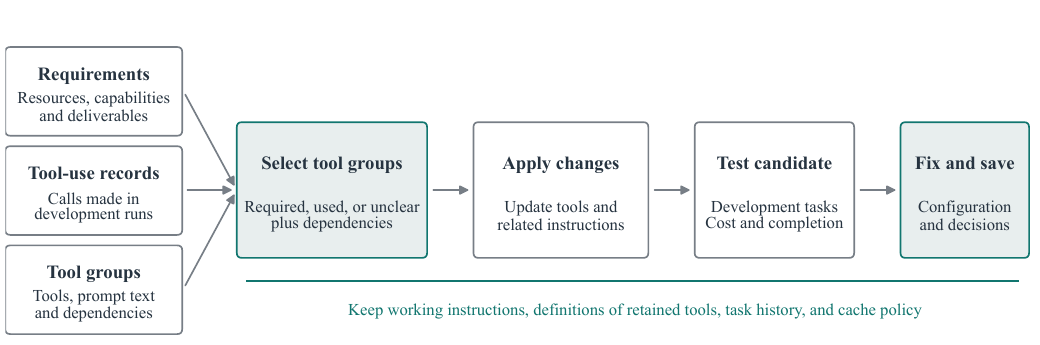}
\caption{Automatic selection and development validation. Deployment requirements, tool-use records, and group dependencies guide what we remove. Charges and completion on development tasks guide adoption before we evaluate the fixed configuration on new tasks.}
\label{fig:method}
\end{figure*}

\section{Method Design}
\label{sec:method}
Our starting observation is that a deployment can pay for the same tool definitions on many requests while using only a small subset of those tools across tasks. This creates an opportunity to choose a smaller configuration once for the deployment and reuse it across runs. A tool that goes unused in development may still be required on a new task or support another tool. Removing it can also change the agent's behavior and offset the input savings. We therefore use deployment requirements and available tool-use evidence to select a candidate. Development comparisons measure cost and task completion to decide whether to adopt it (Figure~\ref{fig:method}).

\subsection{Inputs to Tool Selection}
To decide what a deployment can omit, we need to know both what the agent must be able to do and what it actually uses. Deployment requirements give the first part. For local repository work, the agent must be able to read files, edit code, and execute commands to produce a patch. The environment may also make some tools unavailable, such as tools for scheduling a future session. For automatic selection, we run the agent on representative development tasks with all tools available and record its calls. These runs can reveal tools that the agent uses even when the requirements do not name them.

\begin{table}[ht]
\centering\small
\caption{Rules for defining tool groups, illustrated with Claude Code.}
\label{tab:tool_group_rules}
\begin{tabularx}{\columnwidth}{@{}p{0.45\columnwidth}X@{}}\toprule
\multicolumn{1}{@{}c}{\textbf{Rule}} & \multicolumn{1}{c@{}}{\textbf{Example}}\\\midrule
Group tools that support the same operation. & \tool{Bash} runs shell commands and \tool{TaskStop} can stop background tasks. We group them together.\\
\addlinespace[5pt]
Keep supporting tools available across groups. & We link Notebooks to Files so the agent can read notebook files and work with related files when editing a notebook.\\
\addlinespace[5pt]
Associate prompt text with the group it describes. & The list of available skills and instructions for invoking them belong to the \tool{Skill} group.\\\bottomrule
\end{tabularx}
\end{table}

For the automatic procedure, we define tool groups by hand for each harness version to translate requirements and calls into a tool list. We also specify which other groups should remain available to support tasks that use each group. Table~\ref{tab:tool_group_rules} summarizes these decisions, and Table~\ref{tab:tool_groups} lists the dependencies we specified for Claude Code. We reuse these definitions across deployments that use the same harness version.

\subsection{Automatic Selection of Tool Groups}
We first identify which tool groups the deployment allows and which groups it needs. We start with the groups required by the deployment or needed for the harness to operate. We also keep any allowed group whose role is unclear. For each group we keep, we add its direct and indirect dependencies using the rules specified for the harness version.

\begin{algorithm}[!t]
\caption{Automatic selection and development validation}
\label{alg:compile}
\small
\begin{algorithmic}[1]
\Require Tool groups $\mathcal{I}$, dependencies $D$, deployment requirements $K$, tool-use records $H$
\State Identify $G_{\mathrm{excluded}}$ and $G_{\mathrm{required}}$
\State Identify $G_{\mathrm{used}}$ and allowed but uncertain groups $G_{\mathrm{uncertain}}$
\If{$G_{\mathrm{excluded}}\cap(G_{\mathrm{required}}\cup G_{\mathrm{used}})\ne\varnothing$}
  \State \Return conflict with deployment constraints
\EndIf
\State $R\gets G_{\mathrm{required}}\cup G_{\mathrm{used}}\cup G_{\mathrm{uncertain}}$
\If{$H$ is incomplete}
  \State $R\gets\mathcal{I}\setminus G_{\mathrm{excluded}}$
\EndIf
\State $R\gets\operatorname{closure}_{D}(R)$
\If{$R\cap G_{\mathrm{excluded}}\ne\varnothing$}
  \State \Return dependency conflict
\EndIf
\State $c\gets\operatorname{native\_adapter}(R)$
\State Compare $c$ with Original on paired development tasks
\If{total charges fall and there is no repeated regression}
  \State Save the selection record and freeze $c$
  \State \Return $c$
\EndIf
\State \Return no reduced configuration accepted
\end{algorithmic}
\end{algorithm}

\begin{table*}[!t]
\centering\small
\caption{Full configuration definitions.}
\label{tab:configs_full}
\begin{tabularx}{\textwidth}{@{}llXX@{}}\toprule
\textbf{Configuration} & \textbf{Harness} & \textbf{Exposed capabilities} & \textbf{Instructions and execution}\\\midrule
Raw & Claude Code & Full tool set & Default style; native working guidance\\
Original (Concise) & Claude Code & Full tool set & Official Concise style; native guidance\\
Specialized (Manual) & Claude Code & Bash, Read, Edit, Write & Official Concise style; native guidance\\
Specialized (Automatic) & Claude Code & Bash, Read, Edit, Write, and TaskStop & Original working instructions and Concise output style\\
Deployment exclusions only & Claude Code & Removes groups ruled out by deployment constraints & Keeps unused groups\\
Bare + concise & Claude Code & Bare-mode Bash, Edit, Read schemas & Minimal runtime plus \emph{Be concise.}\\
No Write & Claude Code & Specialized without Write & Same style and guidance as Specialized\\
Reduced guidance & Claude Code & Specialized's four tools & Guidance and style replaced by \emph{Be concise.}\\
Native ToolSearch & Claude Code & Native loaded and deferred groups & Native search enabled; official Concise style\\
Original & Codex & Full Codex tool set & Native system and developer instructions\\
Specialized & Codex & Keeps coding tools and removes selected capabilities & Original execution rules and shorter reporting instructions\\
Presentation only & Codex & Same tools as Original & Only reporting and presentation reduced\\\bottomrule
\end{tabularx}
\end{table*}

We use the tool-call records from development runs to supplement this initial set. For each tool identified in these records, we retain its group and its dependencies. With complete records, we remove allowed groups that remain outside the resulting set. With incomplete records, we keep every group the deployment allows because some calls may be missing. Algorithm~\ref{alg:compile} gives the selection and adoption steps.

\subsection{Applying the Configuration}
The aim is to remove the recurring cost of presenting selected tools and their instructions. Removing a tool definition saves only part of that cost if the prompt still describes the tool. We therefore remove both the definitions and the prompt text specific to the removed groups, such as lists of available skills or agents. We use Claude Code's built-in tool filter and apply version-checked edits to outgoing requests for Codex.

Before the experiments, we compared the requests generated before and after removing the selected tools and their instructions to check that the tool list and prompt text changed as intended (Appendix~\ref{app:method}).

\subsection{Criteria for Adopting the Reduced Configuration}
\label{sec:adoption}
We compare full runs with the original and reduced configurations on the same development tasks. We adopt a candidate if its total recorded charges are lower than the original's and it has no repeated regression, meaning that it does not repeatedly fail a task that the original configuration completes.

If a candidate shows a repeated regression, the groups removed for lack of recorded use can be restored to form another candidate, subject to the same adoption rule. We fix an accepted configuration before testing it on new tasks.

\section{Experiments}
\label{sec:results}

\subsection{Experimental Setup}
\label{sec:setup}
We compare \emph{Specialized} with the corresponding original configuration on terminal and repository tasks. The reference is the full tool set with the Concise output style in Claude Code and the default configuration in Codex. Within each comparison, we hold the model, gateway route, task instructions, resources, deadlines, and grading fixed. We use Claude Code 2.1.293 \citep{claudecode} with Haiku 5.5, Sonnet 5.5, and GPT-6 Luna at high reasoning effort, and Codex CLI 0.154.0 \citep{codex} with GPT-6 Luna Pro.

\paragraph{Configuration and development validation.}
For local workspace tasks, we manually selected Bash, Read, Edit, and Write using the deployment requirements and a pilot. We fixed this configuration for the main Terminal-Bench comparisons and the Claude Code ablations. Automatic selection from 60 Original (Concise) runs recovered those four tools and retained TaskStop in Bash's shell/process group. The agent called TaskStop three times in those runs. We validated and froze the automatically selected candidate for new-task evaluation. The Codex adapter retains the coding tools and removes capabilities outside the deployment requirements. Table~\ref{tab:configs_full} lists the tools and instructions for each configuration.

\begin{table}[ht]
\centering\small
\caption{Tasks and repetitions per configuration.}
\label{tab:design}
\begin{tabularx}{\columnwidth}{@{}Xr@{}}\toprule
\textbf{Comparison} & \textbf{Tasks $\times$ reps}\\\midrule
Terminal-Bench (Haiku) & $50\times3$\\
Terminal-Bench (Sonnet and Luna, each) & $20\times2$\\
SWE-bench Verified (Codex) & $24\times2$\\
Development validation & $6\times2$\\
New SWE-bench Pro tasks & $20\times2$\\
New Terminal-Bench tasks (exploratory) & $4\times2$\\
ToolSearch and component studies (each) & $16\times3$\\
SHarP comparison & $20\times2$\\\bottomrule
\end{tabularx}
\end{table}

\begin{figure*}[t]
\captionsetup{type=table}
\centering\small
\caption{Reductions in recorded charges and observed completion rates. Completion rates show Original $\to$ Specialized. Claude Code compares Specialized (Manual) on Terminal-Bench and Specialized (Automatic) on SWE-bench Pro with Original (Concise). Codex uses its default configuration as Original. Brackets give 95\% confidence intervals where reported.}
\label{tab:main}
\begin{tabularx}{\textwidth}{@{}lXrl@{}}\toprule
\textbf{Harness / model} & \textbf{Workload} & \textbf{Completion rate} & \textbf{Charge reduction}\\\midrule
Claude Code / Haiku & Terminal-Bench & $78.0\%\to 78.0\%$ & $24.2\%\ [14.6,33.8]$\\
Claude Code / Sonnet & Terminal-Bench & $72.5\%\to 77.5\%$ & $28.6\%\ [7.7,48.1]$\\
Claude Code / Luna & Terminal-Bench & $67.5\%\to 67.5\%$ & $48.5\%\ [7.8,66.9]$\\
Codex / Luna Pro & SWE-bench Verified & $54.2\%\to 56.3\%$ & $23.2\%\ [13.8,33.1]$\\
\addlinespace
Claude Code / Haiku & New SWE-bench Pro tasks & $97.5\%\to95.0\%$ & $15.0\%\ [-26.3,39.3]$\\
Claude Code / Haiku & New Terminal-Bench tasks (exploratory) & $50.0\%\to62.5\%$ & $6.9\%$\\\bottomrule
\end{tabularx}
\end{figure*}

\begin{figure*}[!htbp]
\centering\includegraphics[width=0.9 \textwidth]{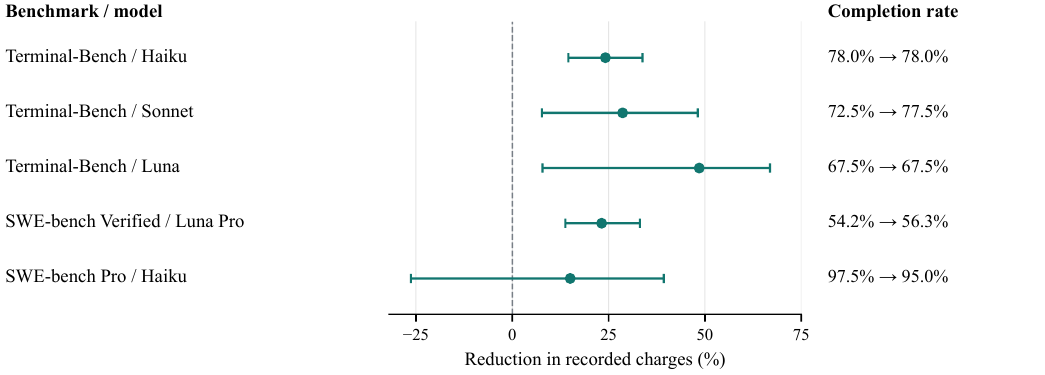}
\caption{Recorded-charge reductions and completion rates for the main specialization comparisons with intervals. Error bars show 95\% intervals. The vertical line marks equal charges. The Terminal-Bench results use the manual configuration and the SWE-bench Pro result uses the automatic configuration fixed after development validation.}
\label{fig:main}
\end{figure*}

\paragraph{Tasks and repetitions.}
Table~\ref{tab:design} gives the sample sizes. The main Terminal-Bench comparison pools two disjoint batches and uses the same configuration throughout \citep{terminalbench}. Sonnet and Luna are each evaluated on the initial batch. The development traces also come from that batch. For new-task evaluation, we sample SWE-bench Pro tasks by repository \citep{swepro} and run a separate comparison on new terminal tasks. Appendix~\ref{app:manual} describes task selection and supplementary comparisons.

Official benchmark graders determine task completion. Unless stated otherwise, the completion rate is the percentage of scheduled runs with a confirmed completion. We measure cost by summing recorded request charges, including charges from unsuccessful runs, and mark missing charges as unknown. With complete billing records, total cost across requests is
\begin{equation}
C=\sum_j(\pi_{j,u}u_j+\pi_{j,r}r_j+\pi_{j,w}w_j+\pi_{j,o}o_j),
\label{eq:bill}
\end{equation}
where $u_j$, $r_j$, and $w_j$ count uncached, cache-read, and cache-written input tokens, respectively, for request $j$, and $o_j$ counts reasoning and visible output tokens. The price per token $\pi_{j,k}$ for token category $k$ on request $j$ includes any surcharge for long inputs.

Cost reduction is one minus the ratio of total recorded charges for the two configurations, with the reduced configuration in the numerator. We pair runs by task and repetition and compute confidence intervals by resampling whole tasks with their repetitions. Appendix~\ref{app:results} reports missing billing records and grades.

\begin{figure*}[t]
\centering\includegraphics[width=0.9 \textwidth]{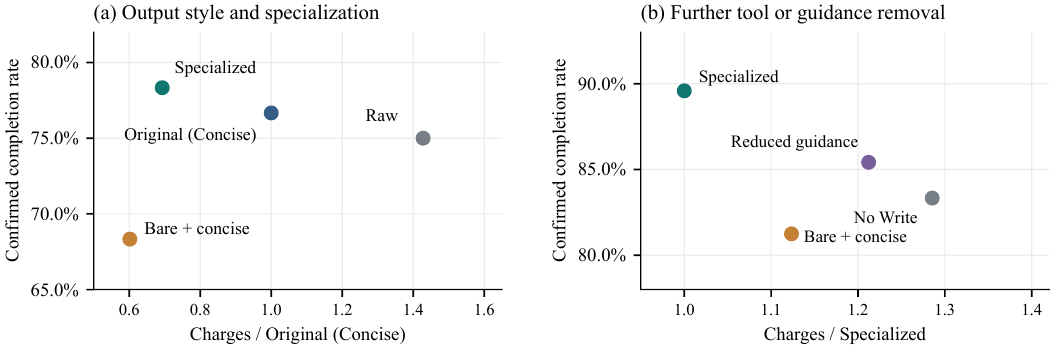}
\caption{Two Claude Code experiments with Haiku. Panel (a) compares output style and tool selection on TB20, with charges relative to Original (Concise). Panel (b) compares further tool or guidance removal on TB16, with charges relative to Specialized. The vertical axes show confirmed completion rates.}
\label{fig:tradeoffs}
\end{figure*}

\subsection{Main Evaluation}
\label{sec:generated}
\paragraph{Terminal and repository benchmarks.}
Table~\ref{tab:main} and Figure~\ref{fig:main} show lower recorded charges across the three Terminal-Bench model comparisons and the Codex repository comparison. With Haiku on Terminal-Bench, charges fall from \$4.7759 to \$3.6216 (24.2\%), with a 78.0\% completion rate under each configuration. Specialized has lower recorded charges on 44 of the 50 tasks when summing the three repetitions for each task (Figure~\ref{fig:tasks}). The aggregate saving persists when requests are repriced at base rates (18.5\%) and when the analysis is restricted to pairs with complete billing records (32.6\%).

With the same specialized tool set, Sonnet and Luna record charge reductions of 28.6\% and 48.5\%, with completion rates of 77.5\% versus 72.5\% for Sonnet and 67.5\% for both Luna configurations. On SWE-bench Verified, the specialized Codex configuration records 23.2\% lower charges and completes 56.3\% of runs compared with 54.2\% for Original.

\subsubsection{Development Validation and New-Task Evaluation}
\label{sec:validation_transfer}
We evaluated the automatically selected candidate on six Terminal-Bench development tasks, with two repetitions per configuration. It reduced recorded charges from \$0.4579 to \$0.2540 (44.5\%) and completed 11 of 12 runs compared with 12 of 12 for Original (Concise). The single missed completion did not recur, so the candidate met the adoption rule in Section~\ref{sec:adoption}. Appendix~\ref{app:transfer} reports the other configurations on these tasks.

We froze the candidate and applied it unchanged to 20 new SWE-bench Pro tasks, with two runs per task. It completes 95.0\% of runs compared with 97.5\% for Original (Concise). Recorded charges fall from \$1.2309 to \$1.0459 (15.0\%), with a 95\% interval spanning a 26.3\% increase to a 39.3\% reduction.

In an exploratory comparison on four new Terminal-Bench tasks, with two runs per task, the manual configuration records 6.9\% lower charges and completes five of eight runs, compared with four of eight for Original (Concise). Appendix~\ref{app:transfer} compares both specialized configurations on these same tasks.

\subsection{Alternative Configurations and Baselines}

\paragraph{Native ToolSearch.}
\label{sec:native_search}
Native ToolSearch defers ten tool definitions from the initial request and keeps those tools available on demand. We compare it with Specialized (Manual) on 16 Terminal-Bench tasks, using the Concise output style and three repetitions per task in both configurations. Specialized reduces total recorded charges from \$1.667 to \$1.495 (10.3\%, 95\% CI $[1.1,19.4]$). It completes 40 of 48 runs (83.3\%), compared with 42 of 48 (87.5\%) for ToolSearch. Its mean request charge is 21.7\% lower, while the request count rises from 412 to 472. The extra requests offset part of the per-request saving. Appendices~\ref{app:setup} and~\ref{app:results} describe the setup checks and the uncertainty in the completion difference.

\paragraph{SHarP pruning.}
The adaptation of SHarP for Claude Code selects Bash and TaskStop after screening and validation (Appendix~\ref{app:baselines}). On TB20, we compare this configuration with Specialized (Manual) on the same 20 tasks with two repetitions each. Their recorded evaluation charges are nearly equal, at \$0.510 for SHarP and \$0.512 for Specialized. Specialized completes 31 of 40 runs (77.5\%), compared with 25 of 40 (62.5\%) for SHarP. Two SHarP runs reach the deadline without a confirmed result and count toward the 40 scheduled runs. This comparison illustrates why the adoption rule considers completion alongside charges.

\paragraph{Output and reporting controls.}
On Terminal-Bench, Original (Concise) reduces charges from \$1.694 to \$1.186 relative to Raw. Specialized retains the Concise style and further reduces charges to \$0.822, completing 78.3\% of runs compared with 76.7\% for Original (Concise), as shown in Figure~\ref{fig:tradeoffs}(a). This matched-style comparison shows that narrowing the tool set and removing its associated instructions yields additional savings after output style is held fixed. In Codex, shortening reporting instructions alone saves 4.7\%, compared with 23.2\% for the full Specialized setting. Together, the controls distinguish savings from shorter reporting from the larger savings observed with deployment-specific configuration.

Appendix~\ref{app:baselines} also compares specialization with history compaction under two caching policies.

\subsection{Tool and Guidance Ablations}
\label{sec:tradeoff}
On TB16, we compare the manual Specialized configuration with three alternatives using the same 16 tasks and three repetitions per task. No Write removes the file-writing tool. Reduced guidance replaces working instructions and output style with \emph{Be concise.} Bare + concise uses the built-in minimal mode with a brief instruction. We ran this ablation separately from the native ToolSearch comparison.

Specialized completes 43 of 48 runs and has the lowest recorded charges in this comparison (\$1.148). No Write, Reduced guidance, and Bare + concise complete 40, 41, and 39 runs, respectively. All three record higher total charges (Table~\ref{tab:ablation}, Figure~\ref{fig:tradeoffs}(b)).

\begin{table}[ht]
\centering\small
\caption{Tool and guidance ablations on 16 Terminal-Bench tasks, with three repetitions per task and 48 official grades per configuration. Recorded charges include unsuccessful runs.}
\label{tab:ablation}
\begin{tabular}{@{}lrrr@{}}\toprule
\textbf{Configuration} & \textbf{Charges} & \textbf{Completion rate} & \textbf{Calls}\\\midrule
Specialized & \$1.148 & 89.6\% & 448\\
No Write & \$1.476 & 83.3\% & 462\\
Reduced guidance & \$1.392 & 85.4\% & 426\\
Bare + concise & \$1.290 & 81.3\% & 454\\\bottomrule
\end{tabular}
\end{table}

One long-running task that every configuration fails accounts for 70.5\% of Specialized's recorded charges and 77.9--81.5\% of the charges for the alternatives. Across the other 15 tasks, each alternative records lower aggregate charges than Specialized. The cost ordering is therefore sensitive to this failed task. The failure logs also show artifacts that pass agent-authored checks and then fail official grading because of mismatched module names or an incompatible request field. Appendix~\ref{app:components} gives the cost breakdown and the failure examples.

\section{Discussion}
\label{sec:discussion}
Specialization reduces recorded charges in the pooled terminal comparison and on held-out SWE-bench Verified tasks. The comparison on new SWE-bench Pro tasks shows a lower observed cost with a wide interval. The results from native tool search and further removal illustrate why development validation measures the full run. A cheaper request can be offset by additional calls, and removing a capability can change task completion. Appendix~\ref{app:cost} separates base-rate charges and surcharges.

The selection procedure depends on deployment requirements, tool-use evidence, and tool groups and dependencies defined for the harness. It keeps allowed groups when records are incomplete. A tool that was unused in development can still be needed on a new task, so we evaluate the frozen configuration on the intended workload.

\section{Conclusion}
Specialization by subtraction uses deployment requirements and tool-use evidence to select a smaller tool set, applies the changes through a harness adapter, and evaluates the configuration over full task runs. Across the pooled terminal tasks and held-out SWE-bench Verified tasks, it lowers recorded charges with similar observed completion rates. A fixed specialized configuration also runs on new repository tasks, with uncertainty in the size and direction of the cost change.

{\small\setlength{\bibsep}{3pt}
\bibliographystyle{plainnat}
\bibliography{references}}

\onecolumn
\appendix
\section{Tool Groups and Implementation}
\label{app:method}

\subsection{Deployment Requirements and Tool Groups}
The evaluated Claude Code deployment excludes future-session scheduling and the host findings interface. Web access, subagents, notebooks, skills, and extra working copies remain available for selection from development evidence. Table~\ref{tab:tool_groups} gives the tool groups and dependencies used by the automatic procedure.

\begin{table}[!htbp]
\centering\small
\caption{Tool groups and manually specified dependencies for Claude Code 2.1.293. The full tool set contains 20 tools.}
\label{tab:tool_groups}
\begin{tabularx}{\columnwidth}{@{}lXl@{}}\toprule
\textbf{Group} & \textbf{Tools or role} & \textbf{Depends on}\\\midrule
Shell/process & Bash, TaskStop & None\\
Files & Read, Edit, Write & None\\
Agents & Agent, ListAgents, SendMessage, Workflow & Shell/process\\
Scheduling & CronCreate, CronDelete, CronList, ScheduleWakeup & None\\
Worktrees & EnterWorktree, ExitWorktree & Shell/process\\
Notebooks & NotebookEdit & Files\\
Skills & Skill, plus the skill list and invocation instructions & None\\
Web & WebFetch, WebSearch & None\\
Findings interface & ReportFindings & None\\\bottomrule
\end{tabularx}
\end{table}

Tool-use profiles are collected for a fixed harness version, model, output style, and workload. The profiler aggregates the complete request and response logs and deduplicates call identifiers within each run. Automatic selection uses the 60 Original (Concise) runs on TB20. These records contain five tools and no web calls. The resulting configuration retains Bash, Read, Edit, Write, and TaskStop, removing 17,196 prompt tokens compared with 17,490 for the manual four-tool configuration.

\subsection{Applying and Checking the Configuration}
Claude Code uses its native tool filter and the official Concise style. Codex uses version-checked edits to outgoing requests. We compare emitted requests with the original configuration to check the selected tools and associated prompt changes. Retained tool definitions, working instructions, model, reasoning effort, context settings, cache markers, and permissions remain unchanged.

The automatic procedure records why each group is kept or removed. Required groups, groups identified in the development records, and dependencies of retained groups remain available. Selection uses the existing full-tool records rather than a separate ablation run for every group.

For Codex, Specialized removes user-input, goal, collaboration, and sleep tools with their associated instructions. It retains coding tools, repository rules, permissions, and continuation instructions. Presentation only retains the original tools and shortens reporting instructions.

\section{Experimental Settings and Task Sets}
\label{app:setup}
\label{app:manual}

\subsection{Models, Tasks, and Configurations}
Claude Code uses Haiku 5.5 (2026-10-07), Sonnet 5.5 (2026-09-28), and GPT-6 Luna (2026-09-22), all at high effort. Codex uses GPT-6 Luna Pro for the held-out repository comparison and GPT-6 Luna for the earlier terminal comparison. Repository protocols disable web tools.

TB20 contains the initial 20 Terminal-Bench tasks and supplies the automatic procedure's development records. TB30 adds 30 disjoint tasks selected under resource limits fixed before model calls; TB50 pools both sets. TB16 contains the 16 TB30 tasks requiring no GPU, at most one CPU and 2\,GiB memory, and an original agent deadline of at most 1,200 seconds. The Codex comparison uses 24 held-out SWE-bench Verified tasks \citep{swebench,verified}. New SWE-bench Pro tasks are sampled by repository after the automatic configuration is fixed.

The manual four-tool configuration was designed in an early local-workspace pilot and kept unchanged for the larger comparisons. Table~\ref{tab:cohorts} identifies the task sets, repetitions, and configurations.

\begin{table}[ht]
\centering\small
\caption{Task sets and repetitions per configuration. TB50 combines TB20 and TB30.}
\label{tab:cohorts}
\begin{tabularx}{\textwidth}{@{}llX@{}}\toprule
\textbf{Set} & \textbf{Tasks $\times$ reps} & \textbf{Comparison}\\\midrule
TB20 / Haiku & $20\times3$ & Raw, Original (Concise), Specialized, Bare + concise\\
TB30 / Haiku & $30\times3$ & Original (Concise) versus Specialized\\
TB20 / Sonnet and Luna (each) & $20\times2$ & Original (Concise) versus Specialized\\
Verified / Codex & $24\times2$ & Original versus Specialized and Presentation only\\
Development validation & $6\times2$ & Original (Concise), Specialized (Manual), Specialized (Automatic), and Deployment exclusions only\\
New Terminal-Bench & $4\times2$ & Original (Concise) versus Specialized (Manual) and Specialized (Automatic)\\
New SWE-bench Pro & $20\times2$ & Original (Concise) versus Specialized (Manual) and Specialized (Automatic)\\
TB16 / native search & $16\times3$ & Native ToolSearch versus Specialized\\
TB16 / components & $16\times3$ & Specialized versus No Write, Reduced guidance, Bare + concise\\\bottomrule
\end{tabularx}
\end{table}

The two Haiku batches contribute differently to the pooled Terminal-Bench result. On TB20, Specialized lowers charges by 30.7\%, with completion rates of 78.3\% versus 76.7\% for Original (Concise). On TB30, it lowers charges by 22.0\%, with completion rates of 77.8\% versus 78.9\%.

\subsection{Execution and Reproduction}
On the original gateway route, Claude Code 2.1.293 sends all tool definitions with built-in tool search disabled. The separate ToolSearch comparison enables \tool{ENABLE\_TOOL\_SEARCH}. We checked the loaded and deferred definitions and the round trip from a tool reference to its invocation. Setup checks are excluded from task totals.

The TB30 evaluation replaces runs affected by a scheduler fault and retains unaffected runs. The interrupted attempts and their charges are archived separately from the reported comparison. Confidence intervals use 10,000 task-cluster resamples with seed 20261031; Codex retains the intervals from its original analysis.

The source package includes the configuration generator, saved configurations, per-run records, and figure data. Tables and figures can be reproduced offline. Full reruns require the specified harness versions, task images, and API access.

\section{Cost Accounting and Execution Changes}
\label{app:cost}
\label{app:prices}

\subsection{Fixed-Request Estimates}
\label{sec:realized}
We estimate the direct input saving by holding the original request sequence fixed and pricing the removed tokens at base rates:
\begin{equation}
\R=\sum_j(\bar\pi_u b_{j,u}+\bar\pi_r b_{j,r}+\bar\pi_w b_{j,w}),
\label{eq:rebate}
\end{equation}
where $b_{j,k}$ is the number of removed tokens in category $k$ on request $j$, and $\bar\pi_k$ is its base price per token. The categories $u$, $r$, and $w$ denote uncached input, cache reads, and cache writes. Allocation across categories uses measured prompt differences and the cache counters returned by the original configuration.

\begin{table}[!htbp]
\centering\small
\caption{Base rates charged by the gateway, in USD per million tokens.}
\label{tab:tariffs}
\setlength{\tabcolsep}{4pt}
\begin{tabular}{@{}lrrrr@{}}\toprule
\textbf{Model} & \textbf{Uncached} & \textbf{Cache read} & \textbf{Cache write} & \textbf{Output}\\\midrule
Haiku 5.5 & 0.10 & 0.01 & 0.125 & 0.50\\
Luna in Claude Code & 0.10 & 0.01 & 0.125 & 0.50\\
Sonnet 5.5 & 2.00 & 0.10 & 2.50 & 10.00\\\bottomrule
\end{tabular}
\end{table}

Table~\ref{tab:tariffs} gives the measured Claude Code gateway rates. Haiku requests above 100,000 input tokens incur a fivefold rate; no Sonnet run incurs this surcharge. Codex uses its recorded charges and original cost analysis. In the 52 Haiku TB20 reference runs from pairs with complete billing records, the removed block accounts for an estimated \$0.158 of the \$0.816 base-rate cost, approximately 19\%.

\begin{table}[!htbp]
\centering\small
\caption{Estimated and observed savings at base rates on TB20. Haiku and Luna use pairs with complete billing records; Sonnet uses recorded charges from all 40 pairs.}
\label{tab:realization}
\begin{tabular}{@{}lrrr@{}}\toprule
\textbf{Cohort} & \textbf{Pairs} & \textbf{Estimated $\R$} & \textbf{Observed}\\\midrule
Luna / TB20 & 39 & \$0.147 & \$0.502\\
Sonnet / TB20 & 40 & \$1.490 & \$1.320\\
Haiku / TB20 & 52 & \$0.158 & \$0.122\\\bottomrule
\end{tabular}
\end{table}

The Sonnet and Luna estimates were computed before their Specialized runs; the Haiku estimate is retrospective. Of the 40 Sonnet pairs, 35 have complete billing records on both sides. Their observed base-rate saving is \$0.848; Table~\ref{tab:realization} uses the 40-pair comparison.

\subsection{From Input Savings to Full-Run Savings}
The total saving separates into
\begin{equation}
S=S_{\rm in}+S_{\rm out}+S_{\rm tier},
\label{eq:decomp}
\end{equation}
where the first two terms are reductions in base-rate input and output charges, and the third is the reduction in long-input surcharges. All terms subtract Specialized charges from Original charges.

\begin{figure}[ht]
\centering\includegraphics[width=0.45\linewidth]{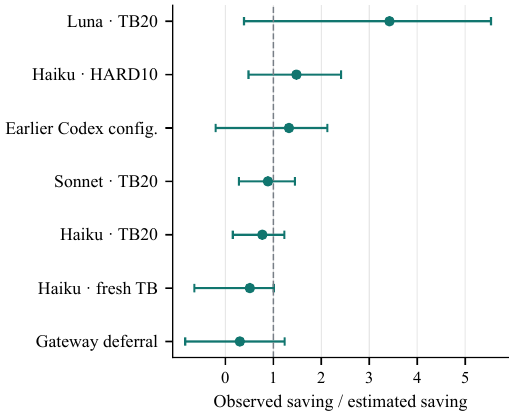}
\caption{Observed savings divided by fixed-request estimates, both at base rates. TB20 points use Table~\ref{tab:realization}; the other comparisons are listed in Table~\ref{tab:realization_extra}. A ratio of one means the savings match the estimate.}
\label{fig:realization}
\end{figure}

For Luna, Sonnet, and Haiku on TB20, the ratios $(S_{\rm in}+S_{\rm out})/\R$ are 3.42, 0.89, and 0.77, with 95\% intervals $[0.39,5.54]$, $[0.28,1.45]$, and $[0.15,1.23]$. In the complete-record Haiku comparison, observed saving comprises \$0.122 at base rates and \$0.174 in surcharges. Repricing all recorded TB50 requests at base rates gives \$3.0684 for Original (Concise) and \$2.4996 for Specialized, an 18.5\% reduction.

Let $s$ be the fractional decrease in mean request cost and $g$ the fractional increase in request count. Total cost falls exactly when
\begin{equation}
(1-s)(1+g)<1
\quad\Longleftrightarrow\quad
g<\frac{s}{1-s}.
\label{eq:break_even}
\end{equation}
A 20\% decrease in mean request cost therefore offsets less than 25\% growth in request count.

\subsection{Accounting Check and Additional Comparisons}
We check the input-cost calculation by resending 564 saved requests from Claude Code, Codex, and OpenCode under two cache-marker policies. Predicted input-cost reductions of 66.9\% and 69.9\% compare with measured reductions of 66.7\% and 69.5\%. Predicted cache coverage is within 2\% of returned counters for 97\% and 100\% of requests, respectively.

\begin{table}[!htbp]
\centering\small
\caption{Additional cost estimates and observations, reported separately because the configurations and task sets differ.}
\label{tab:realization_extra}
\begin{tabular}{@{}lrrr@{}}\toprule
\textbf{Comparison} & \textbf{Pairs} & \textbf{Estimated $\R$} & \textbf{Observed}\\\midrule
Haiku / Pro HARD10 & 10 & \$0.049 & \$0.073\\
Sonnet / Pro HARD10 & 10 & \$0.379 & \$0.162\\
Earlier Codex config. / TB & 62 & \$0.104 & \$0.138\\
Haiku / fresh terminal (Manual) & 8 & \$0.021 & \$0.0105\\
Gateway deferral / TB20 & 55 & \$0.103 & \$0.031\\\bottomrule
\end{tabular}
\end{table}

HARD10 is an earlier ten-task Pro set. The fresh-terminal comparison uses four tasks with two repetitions. The earlier Codex configuration both removes context and adds working instructions. Gateway deferral initially exposes four tools and provides a search tool for sixteen deferred tools; the search tool is not invoked in its 60 runs.

\subsection{Cost of Editing History}
For a base-rate illustration, suppose a history edit removes $k$ tokens that would otherwise be read from cache on each of $n$ later requests, invalidates a cached suffix of $v$ tokens that must be written once in place of a cache read, and costs $c_{\rm aux}$ to perform. Its direct cost change is
\begin{equation}
\Delta C_{\rm history}=-kn\pi_r+v(\pi_w-\pi_r)+c_{\rm aux},
\label{eq:history_cost}
\end{equation}
where $\pi_r$ and $\pi_w$ are cache-read and cache-write prices per token. At the Haiku base rates, the edit saves money when $kn>11.5v+c_{\rm aux}/\pi_r$, holding execution behavior fixed. Static specialization instead sets the common prefix before task execution and reuses it across runs.

\section{Development Validation and New-Task Evaluation}
\label{app:transfer}
Table~\ref{tab:generated_all} compares the manual and automatic configurations on the same development and new-task sets. On six development tasks, Specialized (Automatic) reduces charges by 44.5\% and completes 11 of 12 runs, compared with 12 of 12 for Original (Concise). Deployment exclusions only completes 91.7\% of runs for \$0.2509. The four development configurations cost \$1.2106 in total.

\begin{table}[ht]
\centering\small
\caption{Completion rates and recorded charges for development and new-task evaluation. Each row is a separate comparison.}
\label{tab:generated_all}
\begin{tabular}{@{}lrrr@{}}\toprule
\textbf{Task set} & \textbf{Original (Concise)} & \textbf{Specialized (Manual)} & \textbf{Specialized (Automatic)}\\\midrule
6 development tasks & $100.0\%$, \$0.4579 & $91.7\%$, \$0.2478 & $91.7\%$, \$0.2540\\
4 fresh terminal tasks & $50.0\%$, \$0.1531 & $62.5\%$, \$0.1426 & $62.5\%$, \$0.1680\\
20 fresh Pro tasks & $97.5\%$, \$1.2309 & $92.5\%$, \$1.1171 & $95.0\%$, \$1.0459\\\bottomrule
\end{tabular}
\end{table}

On the four new terminal tasks, both specialized configurations complete five of eight runs against four of eight for Original (Concise). Charges fall by 6.9\% with the manual configuration and rise by 9.7\% with the automatic configuration.

\begin{figure}[!htbp]
\centering\includegraphics[width=0.45\linewidth]{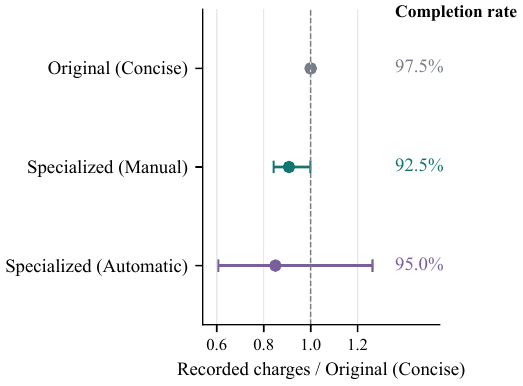}
\caption{Evaluation on 20 new SWE-bench Pro tasks. Points and 95\% task-cluster intervals show recorded charges relative to Original (Concise). Completion rates use 40 runs per configuration.}
\label{fig:generated}
\end{figure}

The fixed automatic configuration records 15.0\% lower charges on the new Pro tasks, with a 95\% interval of $[-26.3,39.3]$. It completes 95.0\% of runs, compared with 97.5\% for Original (Concise) and 92.5\% for the manual configuration.

\section{Billing Coverage and Task-Level Results}
\label{app:results}
\label{app:coverage}
Recorded charges sum the available request receipts; missing charges remain unknown. Table~\ref{tab:coverage} reports missing records, affected runs, and ungraded runs separately.

\begin{table}[ht]
\centering\small
\caption{Billing and grade coverage. Slash-separated values follow the order of the listed configurations.}
\label{tab:coverage}
\begin{tabularx}{\textwidth}{@{}lXrrrr@{}}\toprule
\textbf{Task set} & \textbf{Configurations} & \textbf{Runs} & \textbf{\shortstack{Missing billing\\records}} & \textbf{\shortstack{Runs with\\missing records}} & \textbf{\shortstack{Runs without\\a grade}}\\\midrule
TB20 & Original (Concise) / Specialized & $60/60$ & $6/5$ & $5/4$ & $1/1$\\
TB30 & Original (Concise) / Specialized & $90/90$ & $19/19$ & $14/11$ & $0/1$\\
TB50 & Original (Concise) / Specialized & $150/150$ & $25/24$ & $19/15$ & $1/2$\\
Sonnet TB20 & Original (Concise) / Specialized & $40/40$ & $3/2$ & $3/2$ & $2/0$\\
Luna TB20 & Original (Concise) / Specialized & $40/40$ & $0/1$ & $0/1$ & $1/1$\\
Fresh Pro & Original (Concise) / Specialized (Manual) / Specialized (Automatic) & $40/40/40$ & $1/0/1$ & $1/0/1$ & $0/0/0$\\
TB16 components & Specialized / No Write / Reduced guidance / Bare + concise & $48/48/48/48$ & $0/1/0/1$ & $0/1/0/1$ & $0/0/0/0$\\
TB16 search & Native ToolSearch / Specialized & $48/48$ & $0/0$ & $0/0$ & $0/0$\\\bottomrule
\end{tabularx}
\end{table}

TB20 has 52 pairs with complete billing records, with a 27.8\% reduction versus 30.7\% using all recorded charges. TB50 has 125 complete pairs, with a 32.6\% reduction versus 24.2\% over all 150 pairs. These complete-pair results describe a separate subset. Both configurations in the ToolSearch comparison have complete billing records.

Among 148 TB50 pairs with both grades, the completion difference is 0.0 percentage points, with a 95\% interval of $[-6.0,6.0]$. The native-search difference is $-4.2$ points, with interval $[-14.6,4.2]$. Ungraded outcomes in Table~\ref{tab:coverage} arise at verifier or agent deadlines. The Codex analysis contains 24 tasks after two technical exclusions; Presentation only retains one run that reached the study's execution limit.

\begin{figure}[ht]
\centering\includegraphics[width=\textwidth]{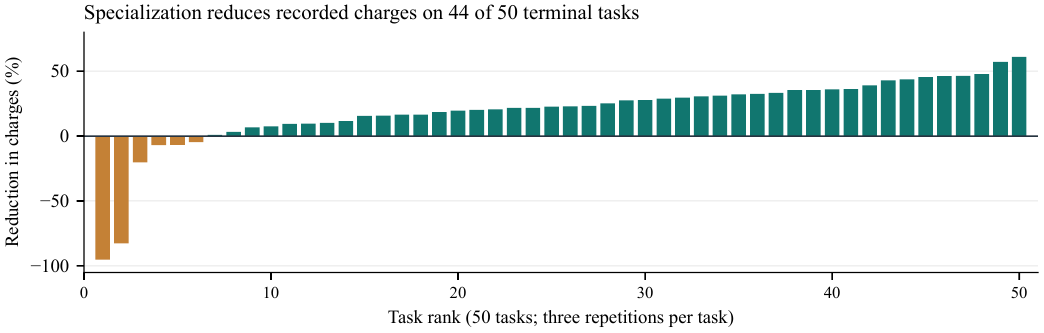}
\caption{Task-level TB50 charge reductions, summing each task's three repetitions. Negative values indicate higher Specialized charges. All 50 tasks are shown.}
\label{fig:tasks}
\end{figure}

\section{Tool and Guidance Ablations}
\label{app:components}
\begin{figure}[ht]
\centering\includegraphics[width=0.45\linewidth]{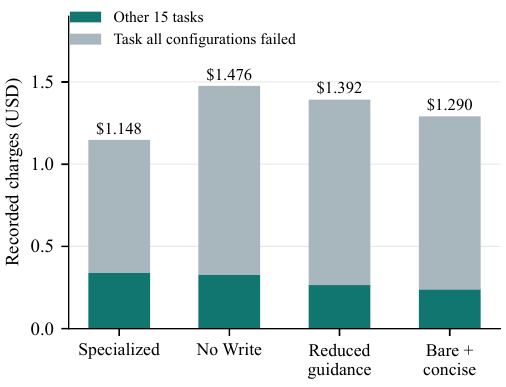}
\caption{TB16 charges for the task all configurations failed and for the other tasks.}
\label{fig:concentration}
\end{figure}

The full-run results appear in Table~\ref{tab:ablation}. Relative to Specialized, charges rise by 28.5\% for No Write, 21.2\% for Reduced guidance, and 12.3\% for Bare + concise. Figure~\ref{fig:concentration} separates the long task that all configurations fail from the remaining 15 tasks.

All long-input surcharges occur on the shared failed task. At base rates, No Write, Reduced guidance, and Bare + concise change charges by $+10.0\%$, $+1.0\%$, and $-5.7\%$ relative to Specialized. The component and native-search comparisons use separate paired runs.

Inspection covers all 24 saved runs on the two tasks responsible for Specialized's four additional completions over Bare + concise. In the inference task, failing No Write and Bare + concise runs apply unsupported mean/std normalization, while passing runs retain simple pixel scaling. In the service task, the failures involve renamed generated modules or an incompatible request field. These service artifacts pass agent-authored checks but fail the official client.

\subsection{Additional Repository Comparison}
\label{app:stopped}
A separate Pro study ended early. We compare the nine tasks for which all five configurations finished both repetitions, giving 90 runs (Table~\ref{tab:stopped}). Other interrupted or unmatched runs remain archived.

\begin{table}[!htbp]
\centering\small
\caption{Results on nine repository tasks with both repetitions available for every configuration.}
\label{tab:stopped}
\begin{tabular}{@{}lrr@{}}\toprule
\textbf{Configuration} & \textbf{Charges} & \textbf{Completion rate}\\\midrule
Original (Concise) & \$0.3236 & 88.9\%\\
Specialized (Manual) & \$0.3186 & 88.9\%\\
Specialized (Automatic) & \$0.2805 & 88.9\%\\
SHarP-selected & \$0.2708 & 88.9\%\\
Bare + concise & \$0.1838 & 88.9\%\\\bottomrule
\end{tabular}
\end{table}

These runs incur no long-input surcharge. Specialized (Manual) and Specialized (Automatic) each have one missing billing record. Bare + concise records 42.3\% lower charges than Specialized (Manual), giving a different ordering from the terminal ablation.

\section{Baseline Adaptations}
\label{app:baselines}

\subsection{SHarP}
We use the official implementation at commit \tool{7d3eeb3c}, significance level 0.05, and pruning step three. Eight capability groups can be removed; Bash and TaskStop remain as the executor. Eight screening and four validation tasks come from eligible TB30 tasks, disjoint from the TB20 evaluation.

Screening compares the full configuration with eight single-group removals on eight tasks, for 72 runs. The resulting candidates contain 20, 14, 10, and 2 tools. All complete the four validation tasks; the published lowest-token tie-break selects the two-tool configuration. Evaluation reuses the specified task/repetition-matched Original (Concise) and Specialized controls on TB20. Preparation costs \$4.48. Two SHarP runs reach the 900-second deadline without a confirmed result. On 36 pairs with complete billing records, confirmed completion rates are 63.9\% for SHarP-selected and 75.0\% for Specialized.

\subsection{AgentDiet-Style Compaction}
The same harness and model run Original (Concise), the AgentDiet-style compaction baseline, and Specialized under two cache policies. Every combination runs twice on each TB20 task, for 240 runs. FE-2 retains two static cache markers and places the other two on the earliest tool results.

\begin{table}[ht]
\centering\small
\caption{History compaction and specialization under two caching policies. Charges include unsuccessful runs.}
\label{tab:diet}
\begin{tabular}{@{}llrrr@{}}\toprule
\textbf{Cache treatment} & \textbf{Metric} & \textbf{Original (Concise)} & \textbf{AgentDiet-style} & \textbf{Specialized}\\\midrule
Default & Recorded charges & \$0.584 & \$0.869 & \$0.455\\
Default & Completion rate & 70.0\% & 67.5\% & 65.0\%\\
FE-2 & Recorded charges & \$0.888 & \$1.059 & \$0.872\\
FE-2 & Completion rate & 65.0\% & 70.0\% & 70.0\%\\\bottomrule
\end{tabular}
\end{table}

Specialized's base-rate savings are \$0.046 under native caching and \$0.056 under FE-2. The history-edit accounting example appears in Appendix~\ref{app:cost}.

\end{document}